\documentclass[conference]{IEEEtran}
\IEEEoverridecommandlockouts
\usepackage{times}
\usepackage[numbers,sort]{natbib}
\usepackage{amsmath}
\usepackage{amssymb}
\usepackage{graphicx}
\usepackage{booktabs}
\usepackage{multirow}
\usepackage[table]{xcolor}
\usepackage[bookmarks=true,hidelinks]{hyperref}
\hypersetup{pdfauthor={Yucong Wang, Zichen Yan, Yichao Gao, Rui Huang, Shen'ao Wang, Lidong Li, Lin Zhao},pdftitle={AeroWAM: Progress-Aware World Action Model for Long-Horizon Aerial Vision-Language Navigation}}

\title{
AeroWAM: Progress-Aware World Action Model for Long-Horizon Aerial Vision-Language Navigation
}

\author{\IEEEauthorblockN{Yucong Wang, Zichen Yan, Yichao Gao, Rui Huang, Shen'ao Wang, Lidong Li, and Lin Zhao}
\IEEEauthorblockA{National University of Singapore, Singapore}
\thanks{The authors are with the Department of Electrical and Computer Engineering, National University of Singapore, Singapore 119077, Singapore (e-mail: \texttt{yucong.wang@u.nus.edu}; \texttt{elezhli@nus.edu.sg}).}}

\begin{document}

\maketitle
\thispagestyle{empty}
\pagestyle{empty}

\begin{abstract}
Aerial vision-language navigation opens new opportunities for greater UAV autonomy. However, existing methods focus largely on short-horizon instructions in open spaces and perform poorly on long-horizon instructions, especially in confined and cluttered environments. We propose AeroWAM, a world action model for aerial navigation that incorporates progress awareness to achieve long-horizon instruction following. First, we develop a compact temporal visual memory and compress historical observations into visual tokens with temporal encodings. Together with the current instruction, these tokens condition a diffusion transformer through cross-attention to generate history-aware actions. Second, we jointly predict a termination signal alongside the flight action and future states, so that termination decisions account for both past progress and anticipated motion outcomes. This progress-aware design substantially improves sub-instruction completion prediction, enabling more reliable long-horizon instruction following. On the IndoorUAV benchmark for 3D UAV navigation, AeroWAM substantially outperforms existing approaches, improving the long-horizon success rate in unseen environments by 26.27 percentage points. To reduce inference cost, we further develop activation-guided pruning and latent-guided distillation, reaching an inference rate of 1.3 Hz on a Jetson Orin NX. Finally, we show that with fully onboard inference, AeroWAM achieves continuous, smooth real-world flight in confined environments while following long-horizon language instructions.
\end{abstract}

\suppressfloats[t]
\begin{figure}[t]
    \centering
    \includegraphics[width=\columnwidth,trim={169.4547bp 145.4526bp 502.1235bp 129.1312bp},clip]{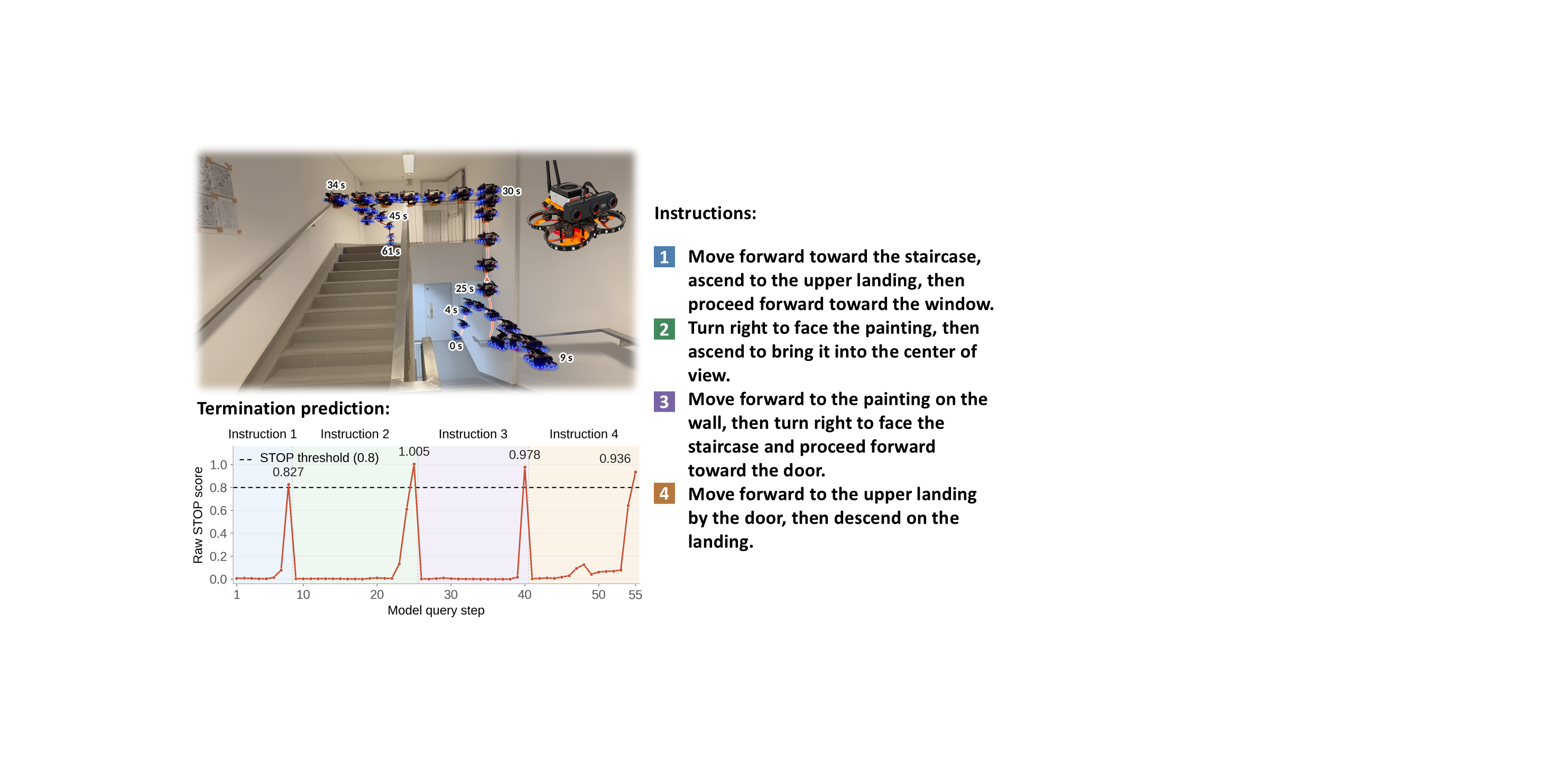}
    \caption{AeroWAM executes an upstairs navigation task following a long-horizon language instruction with fully onboard inference. Predicted termination scores trigger transitions between sub-instructions.}
    \label{fig:onboard_introduction}
\end{figure}

\begin{figure*}[!t]
    \centering
    \includegraphics[width=0.90\textwidth,trim={132.9715bp 247.2214bp 181.4557bp 17.7615bp},clip]{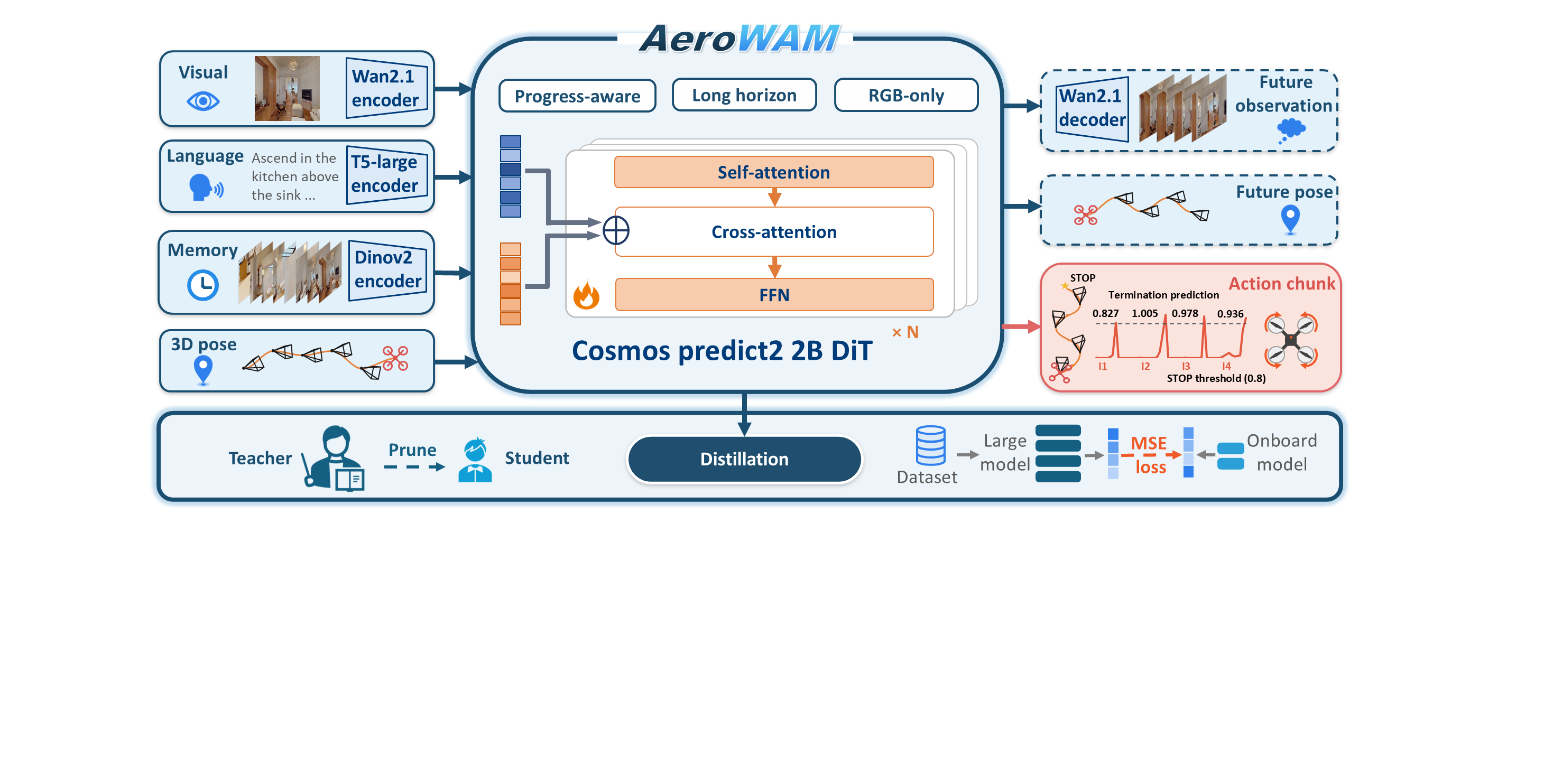}
    \caption{Overview of AeroWAM. Compact visual memory and language instructions condition joint denoising of flight actions, termination signals, and future states through cross-attention, supporting progress-aware instruction following. Activation-guided pruning and latent-guided distillation compress the model for fully onboard inference.}
    \label{fig:aerowam_overview}

\end{figure*}

\section{INTRODUCTION}
\label{sec:intro}

Aerial vision-language navigation (AVLN) holds great potential for advancing UAV autonomy and has attracted growing research interest. However, existing studies focus mostly on short-horizon navigation in open spaces with simple instruction following and perform poorly on long-horizon tasks, especially in confined and cluttered environments. In such settings, frequent references to diverse landmarks and the need for finer judgment of flight progress place heavy demands on a model's reasoning ability. Limited onboard computational resources further complicate real-world deployment.

Several attempts at long-horizon AVLN have emerged recently. One line of work~\cite{zheng2026onfly,fan2026airanchor,li2025skyvln} adopts zero-shot agentic approaches, which draw on the spatial reasoning capabilities of pretrained VLMs, incorporate historical context into navigation decisions, and use task management to track instruction progress. However, approaches relying on remotely hosted VLMs require network access, and communication delays can interrupt continuous flight. Compact models suitable for onboard deployment often struggle with complex spatial relationships in confined environments, causing agents to revisit the same location repeatedly instead of advancing along the instructed route. Another line of work~\cite{zhao2026worldvln,liu2026indooruav,deng2026dreamfly} trains dedicated navigation policies through autoregressive world modeling, instruction decomposition, or compressed visual memory. However, they leave sub-instruction progress largely implicit, and even with explicit termination modeling, agents can reach the goal region yet fail to stop within it~\cite{deng2026dreamfly}, indicating difficulty in judging progress against the instruction.

To address these challenges, we propose AeroWAM, a world action model for long-horizon AVLN that tracks progress explicitly by predicting the probability of sub-instruction termination, and runs fully onboard. First, we design a compact temporal visual memory that compresses historical observations while preserving their temporal order, enabling the model to distinguish completed maneuvers from those yet to be executed. We condition action generation on this memory and the language instruction through cross-attention, and train the model to jointly denoise flight actions, a termination signal for the current sub-instruction, and future visual observations and poses. By jointly modeling motion and completion, we let AeroWAM combine past execution with anticipated motion outcomes to decide when to stop, enabling accurate termination and progress-aware transitions between sub-instructions. To enable onboard inference under limited computational resources, we further develop a compression pipeline that turns the full-size model into a compact student. We initialize the student by activation-guided pruning of the teacher, which retains the knowledge from large-scale video pretraining, and then distill the teacher's predicted latents for action chunks, future poses, and future observations.

Our main contributions are as follows:
\begin{enumerate}
    \item We propose AeroWAM, a world action model that tracks instruction progress explicitly, whereas prior methods leave it largely implicit. We condition action generation on a compact temporal visual memory and the language instruction, and jointly denoise flight actions, a sub-instruction termination signal, and future observations and poses. Termination decisions thus account for both past execution and anticipated motion outcomes, enabling reliable transitions between successive sub-instructions.
    \item We achieve state-of-the-art performance on the public IndoorUAV benchmark. On IndoorUAV-VLA, which requires a final position error below $0.5\,\mathrm{m}$, AeroWAM improves the success rate by $22.39$ percentage points over the strongest baseline. On IndoorUAV-VLN, where instructions average approximately 110 words, it improves the success rate on the unseen split by $26.27$ percentage points, demonstrating substantially stronger long-horizon instruction following.
    \item We enable fully onboard inference at $1.3\,\mathrm{Hz}$ on a Jetson Orin NX in a 3.5-inch UAV, in contrast to the offboard inference of prior world action models~\cite{zhao2026worldvln}. Real-world flights in confined environments validate continuous, smooth execution of long-horizon language instructions.
\end{enumerate}

\section{RELATED WORK}
\label{sec:related}
\subsection{Progress Awareness in Agentic Navigation}
Zero-shot agentic approaches use pretrained vision-language models (VLMs) to predict navigation waypoints.
Some methods~\cite{li2025skyvln,zhang2025citynavagent} store observed landmarks and historical trajectories in memory graphs to support route planning, while others~\cite{zheng2026onfly,fan2026airanchor} add progress monitoring modules that use historical observations and spatial cues to judge subtask completion.
However, pretrained VLMs often lack precise spatial understanding in confined environments, leading to inaccurate waypoints and unreliable instruction following.

\subsection{Progress Awareness in Fine-tuned Navigation Policies}
Fine-tuned navigation policies adapt pretrained backbones to predict executable actions. Many condition on historical observations~\cite{zhao2026worldvln,deng2026dreamfly,gao2026openfly}, but longer histories raise inference cost, while recent-only context may omit earlier landmark cues. Some policies further predict termination signals or goal-progress estimates~\cite{deng2026dreamfly,azuma2026navwam}. However, their prediction accuracy remains limited: agents can reach the goal region yet fail to stop within it~\cite{deng2026dreamfly}. Stopping too early or too late then compounds sub-instruction errors over long horizons. Jointly modeling execution history and anticipated action outcomes to predict sub-instruction completion remains underexplored.

\subsection{Onboard Deployment of Navigation Models}
MiniVLN~\cite{zhu2025minivln} and MAGIC~\cite{wang2026magic} compress navigation models via progressive knowledge transfer and interactive teacher--student learning, respectively. For UAVs, SINGER~\cite{adang2025singer} adopts lightweight visuomotor control, VLA-AN~\cite{wu2025vlaan} accelerates inference through quantization, and OnFly~\cite{zheng2026onfly} runs target generation and progress monitoring at different frequencies. However, these methods do not address compressing world action models, which must also generate future observations.

\section{METHOD}
\label{sec:method}

As illustrated in the middle of Fig.~\ref{fig:aerowam_overview}, AeroWAM is built on the Cosmos-Predict2 2B DiT backbone~\cite{kim2026cosmos, nvidia2025cosmos}, which we adapt to 3D UAV navigation from monocular RGB observations and language instructions. To support long-horizon VLN and onboard inference, AeroWAM introduces three key designs: 1) a compact temporal visual memory, 2) joint prediction of body-frame actions, termination signals, and future states, and 3) model compression. We describe each in turn below.

\subsection{Compact Temporal Visual Memory}
\label{sec:conditioning}

To retain visual evidence of landmarks encountered across the successive maneuvers within a sub-instruction, we build a compact visual memory from historical observations.
For each sub-instruction, we uniformly sample $H=8$ frames from the $n$ available historical observations, including the starting image. The sampling indices are
\begin{equation}
 j_i=\operatorname{round}\!\left(\frac{i(n-1)}{H-1}\right),
 \qquad i=0,\ldots,H-1.
 \label{eq:history_sample}
\end{equation}
When $n<H$, we sample the available historical frames with repetition to obtain $H$ frames in temporal order. Sampling across the available history retains early and intermediate observations that a recent-history window may omit. Each sampled frame is compressed into $P=32$ visual tokens, forming a fixed memory capacity of $256$ tokens. The observation history is reset when execution advances to the next sub-instruction.

To extract visual features from historical observations and preserve their temporal order, we encode each sampled frame with a frozen DINOv2 encoder $\phi$~\cite{oquab2024dinov2}, discard its classification token, and adaptively pool the spatial patch features into $P$ tokens. We then add a fixed sinusoidal temporal embedding $e_i$ to encode the order of the $i$-th sampled frame in the historical sequence:
\begin{equation}
 h_{i,p}=\operatorname{Pool}_{p}\!\left(\phi(I_{j_i})\right)+e_i,
 \qquad p=1,\ldots,P.
 \label{eq:history_token}
\end{equation}

We map the visual memory to the hidden dimension of the diffusion transformer (DiT) using a learned linear layer followed by a GELU activation.
We then let the denoising latents draw on the language instruction and the visual memory through two separate cross-attention branches.
Given latent queries $Q$, language keys and values $(K_\ell,V_\ell)$, and memory keys and values $(K_h,V_h)$, we compute a feature update $\Delta F$ for the denoising latents by summing the two branches:
\begin{equation}
 \Delta F=W_o\!\left[
 \operatorname{Attn}(Q,K_\ell,V_\ell)+
 \operatorname{Attn}(Q,K_h,V_h)\right],
 \label{eq:context_fusion}
\end{equation}
where $W_o$ is a learned output projection.
This design lets action prediction use both the current sub-instruction and historical visual evidence, even when previously observed landmarks have left the camera's field of view.

\subsection{Joint Prediction of Actions, Termination, and Future States}
\label{sec:formulation}

We represent the UAV pose using its 3D position $(x_t,y_t,z_t)$ and yaw angle $\psi_t$. To avoid angular discontinuities, we encode yaw with sine and cosine:
\begin{equation}
 s_t=[x_t,y_t,z_t,\sin\psi_t,\cos\psi_t].
 \label{eq:state}
\end{equation}

To determine when the current sub-instruction is complete, we embed a termination signal in the flight action representation, so that the model predicts motion and completion together. Each action is represented as
\begin{equation}
 a_t=[\Delta f_t,\Delta l_t,\Delta z_t,\Delta\psi_t,b_t],
 \label{eq:action}
\end{equation}
where $\Delta f_t$, $\Delta l_t$, and $\Delta z_t$ are the forward, lateral, and vertical displacements in the UAV body frame, $\Delta\psi_t$ is the yaw change, and $b_t$ is the termination signal for the current sub-instruction. We group $K$ consecutive actions, each carrying its own termination signal, into an action chunk $A_t:=[a_t, a_{t+1},\cdots, a_{t+K-1}]$.

We further encode the action chunk $A_t$, the future observation $I_{t^+}$, and the future pose $s_{t^+}$ as distinct parts of one latent sequence, and jointly denoise them with a single DiT~\cite{kim2026cosmos, nvidia2025cosmos}. The model conditions on the current observation $I_t$, the first image $I_0$ of the current sub-instruction, the UAV state $s_t$, the sub-instruction $\ell_i$, and the visual memory $M_t$:
\begin{equation}
 p_\theta\!\left(A_t,I_{t^+},s_{t^+}\mid I_t,I_0,s_t,\ell_i,M_t\right).
 \label{eq:joint_prediction}
\end{equation}
The memory $M_t$ supplies visual evidence of past flight, while supervision on future observations and poses teaches the model how its actions change the view and pose. Since the termination signal is conditioned on $M_t$ and denoised jointly with future observations and poses, it reflects both past flight and anticipated motion outcomes.

During training, termination labels mark sub-instruction endpoints, with stop actions padding chunks beyond these endpoints. The action target $z^a$ contains normalized demonstration actions and termination signals tiled into the action slot. The future-state target $z^f$ contains encoded future images and normalized poses at the chunk endpoint, capped at the sub-instruction endpoint. We optimize
\begin{equation}
 \mathcal L_{\mathrm{joint}}=\mathbb E_{\sigma,\epsilon}\!\left[
 w(\sigma)\left(
 \|\hat z^a-z^a\|_2^2+
 \|\hat z^f-z^f\|_2^2
 \right)\right].
 \label{eq:policy_loss}
\end{equation}
Here, $\sigma$ scales the Gaussian noise $\epsilon\sim\mathcal N(0,I)$ added to the action and future-state latents, and $w(\sigma)$ follows the EDM loss weighting~\cite{karras2022elucidating} to balance prediction errors across noise levels. The predictions $\hat z^a$ and $\hat z^f$ are supervised by the demonstration targets. We train the DiT, including its memory projection and cross-attention layers, while freezing the visual and language encoders.

In long-horizon tasks, sub-instructions are provided to the model sequentially. When the predicted termination score for the current action reaches the threshold ($b_t \geq 0.8$), we end the current sub-instruction and advance to the next. At each transition, we set the first image $I_0$ to the current observation and reinitialize the visual memory. We repeat this process until the final sub-instruction terminates.

\begin{table*}[t]
\centering
\caption{Results on IndoorUAV-VLA (\%). Excluding AeroWAM-S, best results are in \textbf{bold}, and second-best results are \underline{underlined}. $^\dagger$Distilled student with TensorRT BF16 inference, as deployed onboard.}
\label{tab:indooruav_results}
\small
\setlength{\tabcolsep}{5pt}
\setlength{\aboverulesep}{0.3ex}
\setlength{\belowrulesep}{0.3ex}
\setlength{\arrayrulewidth}{0.3pt}
\renewcommand{\arraystretch}{1.02}
\begin{tabular*}{\textwidth}{@{\extracolsep{\fill}}l|cc|cc|cc|cc@{}}
\toprule
\multirow{2}{*}{\textbf{Model}} & \multicolumn{2}{c|}{\textbf{Easy}} & \multicolumn{2}{c|}{\textbf{Medium}} & \multicolumn{2}{c|}{\textbf{Hard}} & \multicolumn{2}{c}{\textbf{All}} \\
 & SR$\uparrow$ & nDTW$\uparrow$ & SR$\uparrow$ & nDTW$\uparrow$ & SR$\uparrow$ & nDTW$\uparrow$ & SR$\uparrow$ & nDTW$\uparrow$ \\
\midrule
GPT-4o & 30.30 & 12.30 & 4.00 & 6.57 & 1.96 & 4.84 & 11.69 & 9.20 \\
Seq2Seq & 1.60 & 2.63 & 1.20 & 2.74 & 1.03 & 3.03 & 1.33 & 2.74 \\
CMA & 1.28 & 1.75 & 0.75 & 1.94 & 1.03 & 2.01 & 0.99 & 1.88 \\
OpenVLA & 22.52 & 2.89 & 1.19 & 1.12 & 0.00 & 0.12 & 7.81 & 2.42 \\
$\pi_0$-FAST & 18.09 & 8.83 & 5.26 & 2.93 & 1.14 & 2.68 & 8.62 & 4.71 \\
NaVid & 25.31 & 13.10 & 18.21 & 3.21 & 2.31 & 1.72 & 15.82 & 5.28 \\
$\pi_0$ & 46.58 & \underline{14.52} & 21.64 & 7.64 & 7.55 & 4.27 & 27.16 & 9.44 \\
WorldVLN~\cite{zhao2026worldvln} & \underline{49.43} & 13.04 & \underline{37.72} & \underline{14.52} & \underline{41.19} & \underline{12.80} & \underline{41.76} & \underline{13.48} \\
\midrule
\textbf{AeroWAM (Ours)} & \textbf{75.65} & \textbf{48.06} & \textbf{62.54} & \textbf{41.21} & \textbf{45.21} & \textbf{29.91} & \textbf{64.15} & \textbf{41.71} \\
AeroWAM-S (Onboard)$^\dagger$ & 73.28 & 44.39 & 61.11 & 40.01 & 43.04 & 28.30 & 62.30 & 39.64 \\
\bottomrule
\end{tabular*}
\end{table*}

\begin{table*}[t]
\centering
\caption{Results on IndoorUAV-VLN. Excluding AeroWAM-S, best results are in \textbf{bold}, and second-best results are \underline{underlined}. $^\dagger$See Table~\ref{tab:indooruav_results}.}
\label{tab:indooruav_vln_results}
\small
\setlength{\tabcolsep}{5pt}
\setlength{\aboverulesep}{0.3ex}
\setlength{\belowrulesep}{0.3ex}
\setlength{\arrayrulewidth}{0.3pt}
\renewcommand{\arraystretch}{1.02}
\begin{tabular*}{\textwidth}{@{\extracolsep{\fill}}l|cccc|cccc@{}}
\toprule
\multirow{2}{*}{\textbf{Model}} & \multicolumn{4}{c|}{\textbf{Test Seen}} & \multicolumn{4}{c}{\textbf{Test Unseen}} \\
 & NE (m)$\downarrow$ & SR$\uparrow$ & OSR$\uparrow$ & nDTW$\uparrow$ & NE (m)$\downarrow$ & SR$\uparrow$ & OSR$\uparrow$ & nDTW$\uparrow$ \\
\midrule
GPT-4o & 7.96 & 3.69 & 4.67 & 6.96 & 8.52 & 0.56 & 2.78 & 6.82 \\
Seq2Seq & 10.18 & 0.89 & 2.23 & 1.41 & 11.60 & 0.41 & 1.85 & 1.23 \\
CMA & 11.60 & 1.56 & 8.48 & 1.39 & 12.15 & 1.64 & 10.47 & 0.81 \\
$\pi_0$ & 8.35 & 2.92 & 11.50 & 11.87 & 8.81 & 2.83 & 10.02 & 11.69 \\
NaVid & 21.83 & 0.75 & \underline{14.70} & 1.36 & 19.40 & 0.84 & \underline{16.21} & 2.32 \\
OpenFly-Agent & 8.17 & 4.12 & 10.96 & 10.63 & 8.83 & 2.58 & 9.45 & 10.14 \\
IndoorUAV~\cite{liu2026indooruav} & \underline{6.62} & \underline{7.29} & 12.83 & \underline{17.19} & \underline{7.27} & \underline{5.06} & 13.49 & \underline{15.65} \\
\midrule
\textbf{AeroWAM (Ours)} & \textbf{4.22} & \textbf{36.03} & \textbf{46.63} & \textbf{36.59} & \textbf{4.65} & \textbf{31.33} & \textbf{41.46} & \textbf{31.61} \\
AeroWAM-S (Onboard)$^\dagger$ & 4.55 & 31.79 & 43.16 & 33.62 & 4.73 & 30.58 & 40.53 & 30.05 \\
\bottomrule
\end{tabular*}

\end{table*}

\subsection{Model Compression and Continuous Onboard Flight}
\label{sec:compression}
\label{sec:streaming}

\begin{figure*}[t]
    \centering
    \begin{minipage}[t]{0.495\textwidth}
        \centering
        \includegraphics[width=\linewidth]{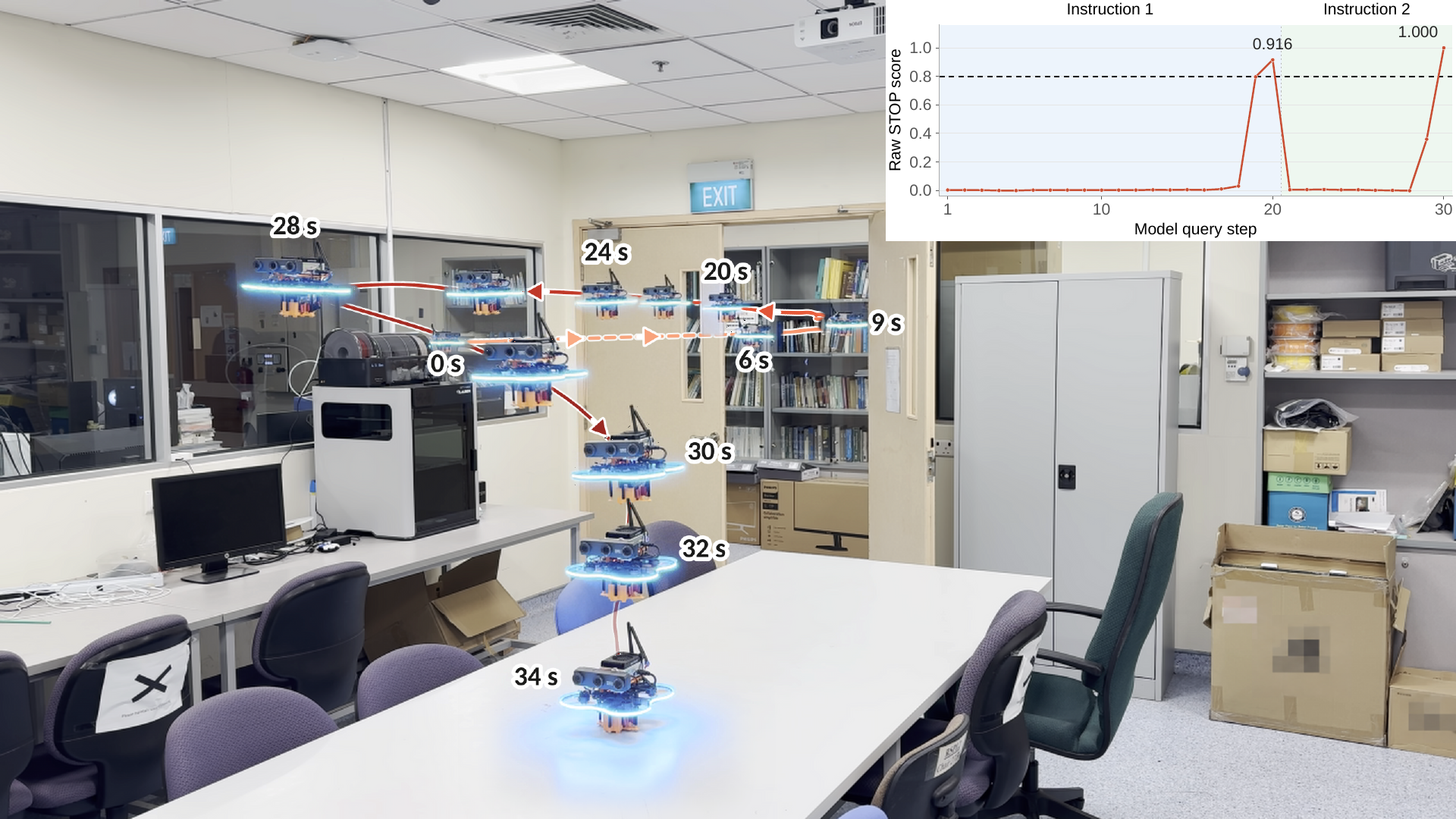}\\[2pt]
        \parbox{0.97\linewidth}{\footnotesize\raggedright
            \textbf{(a) Meeting room.}
            \textit{``Move forward toward the cabinet ahead, then turn right to face the doorway and move forward through it into the meeting room.
            Move forward toward the table, then shift left to bring it into the center of view, then descend toward its surface.''}}
    \end{minipage}\hfill
    \begin{minipage}[t]{0.495\textwidth}
        \centering
        \includegraphics[width=\linewidth]{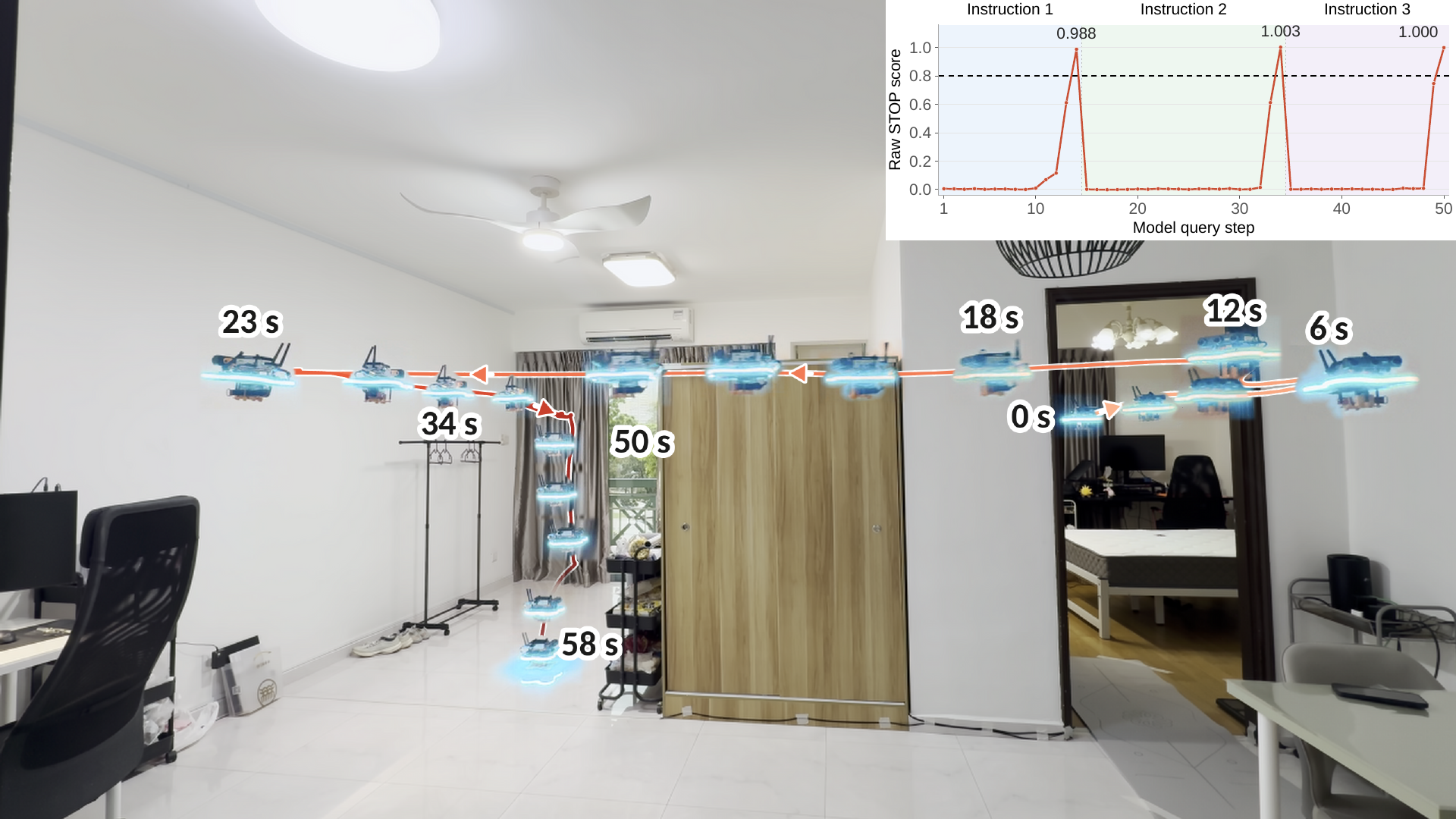}\\[2pt]
        \parbox{0.97\linewidth}{\footnotesize\raggedright
            \textbf{(b) Household.}
            \textit{``Move forward to approach the door, then turn right to face the chair.
            Move forward toward the wall behind the desk, then turn right to face the curtains and move toward them.
            Turn right to face the bed, then descend to the floor in front of it.''}}
    \end{minipage}
    \caption{Real-world onboard flights of AeroWAM executing language instructions in (a) a meeting room and (b) a household environment. Insets show the maximum predicted termination score in each four-action chunk; dashed horizontal lines indicate the stopping threshold of $0.8$.}
    \label{fig:real_flight}

\end{figure*}

To preserve the teacher's progress awareness and future-state prediction capabilities under onboard computational constraints, we initialize a compact student through activation-guided structured pruning. Using a subset of the training data, we progressively remove Transformer blocks that minimally alter action predictions, including termination signals, and future-view predictions. To guide width pruning, we record the feature values output by the teacher's intermediate layers on this subset of the training data and retain channels with larger mean squared feature values. For attention heads and feed-forward neurons, we compute the mean squared magnitude of their contributions after output projection and retain those with higher scores. The student inherits the retained teacher weights, reducing the DiT from approximately 2.19B to 0.66B parameters before latent-guided distillation.

We then align the student's predictions with the frozen teacher in their shared output latent space. Given identical noise inputs and navigation conditions, the student learns to reproduce the teacher's predicted action chunks, including termination signals, and future states:
\begin{equation}
 \mathcal L_{\mathrm{DiT}}=
 \mathbb E\!\left[
 \frac{\left\|M\odot(\widehat Z_S-\widehat Z_T)\right\|_2^2}
      {\|M\|_1}\right],
 \label{eq:dit_distill}
\end{equation}
where $\widehat Z_S$ and $\widehat Z_T$ are the student and teacher predictions, respectively; $M$ is a binary mask that zeroes out positions corresponding to known inputs (the current observation, starting image, and current pose), so that the distillation loss is computed only over predicted actions and future states.

We also compress the visual encoder (Wan2.1)~\cite{wan2025wan} by reducing its channel width and simplifying temporal downsampling for the fixed-length input sequence. The compact encoder retains the original latent dimensions and is trained to match the frozen teacher encoder:
\begin{equation}
 \mathcal L_{\mathrm{enc}}=
 \mathbb E_V\!\left[\operatorname{MSE}\big(E_S(V),E_T(V)\big)\right],
 \label{eq:encoder_distill}
\end{equation}
where $V$ is the input image sequence, and $E_S$ and $E_T$ denote the student and teacher encoders, respectively. This preserves the latent interface to the DiT while reducing encoder parameters from approximately 53.6M to 13.5M.

For continuous onboard flight, we run policy inference asynchronously and concurrently with the execution of planned actions. The UAV continues its current motion during inference, and each returned action chunk updates the flight goal without waiting for the previous goal to be reached. This eliminates pauses between successive predictions.

\section{EXPERIMENTS}
\label{sec:exp}

\subsection{Experimental Setup}
\label{sec:setup}

\indent\textbf{Benchmarks and Metrics.} We use the IndoorUAV dataset~\cite{liu2026indooruav} for training and evaluation. It provides short-horizon IndoorUAV-VLA tasks and long-horizon IndoorUAV-VLN tasks in continuous 3D environments. We report VLA results on the Easy, Medium, and Hard splits and the full test set, and VLN results on the Test Seen and Test Unseen splits. Baseline results in Tables~\ref{tab:indooruav_results} and~\ref{tab:indooruav_vln_results} are taken from WorldVLN~\cite{zhao2026worldvln} and IndoorUAV~\cite{liu2026indooruav}, respectively. We follow the evaluation criteria used in the original baseline evaluations. We report SR and nDTW for VLA, and additionally NE and OSR for VLN:
\begin{itemize}
    \setlength{\itemsep}{0pt}
    \setlength{\parsep}{0pt}
    \item \textbf{SR (Success Rate):} The percentage of episodes that end successfully. For VLA, the UAV must predict STOP with a final position error below $0.5\,\mathrm{m}$ and a yaw error below $45^\circ$. For VLN, the final position must be within $2\,\mathrm{m}$ of the goal.
    \item \textbf{OSR (Oracle Success Rate):} The percentage of VLN episodes in which the UAV comes within $2\,\mathrm{m}$ of the goal at any point along its trajectory.
    \item \textbf{NE (Navigation Error):} The mean 3D Euclidean distance between the UAV's final position and the goal, measured in meters.
    \item \textbf{nDTW (Normalized Dynamic Time Warping):} Trajectory alignment with the reference demonstration. VLA combines position and yaw alignment, whereas VLN measures position alignment only. Scores are reported as percentages; higher is better.
\end{itemize}

\indent\textbf{Implementation Details.} For dataset experiments, we use $H=8$ historical frames with $P=32$ tokens per frame, an action-chunk length of $K=4$, and RGB inputs of $224\times224$ pixels. Training is performed on two NVIDIA H200 GPUs using AdamW with a peak learning rate of $10^{-4}$, a per-GPU batch size of $40$, and eight gradient accumulation steps. For real-world experiments, all student models are deployed on a Jetson Orin NX with $16\,\mathrm{GB}$ of memory using TensorRT with BF16 inference precision. An Insight9 camera provides UAV pose estimates at $100\,\mathrm{Hz}$ and RGB images at $30\,\mathrm{Hz}$.

\subsection{Comparison with State-of-the-Art Methods}
\label{sec:sota}
On IndoorUAV-VLA (Table~\ref{tab:indooruav_results}), successful execution requires the UAV to predict STOP with a final position error below $0.5\,\mathrm{m}$ and a yaw error below $45^\circ$. AeroWAM achieves an overall success rate of $64.15\%$, outperforming WorldVLN by $22.39$ percentage points. On the Hard subset involving successive maneuvers, AeroWAM improves the success rate from $41.19\%$ to $45.21\%$ and nDTW from $12.80\%$ to $29.91\%$. 

On IndoorUAV-VLN (Table~\ref{tab:indooruav_vln_results}), instructions average approximately 110 words, testing long-horizon instruction following. AeroWAM achieves success rates of $36.03\%$ on Test Seen and $31.33\%$ on Test Unseen, exceeding IndoorUAV-Agent by $28.74$ and $26.27$ percentage points, respectively. These gains demonstrate the effectiveness of our approach. In particular, our progress-aware design, supported by temporal visual memory and termination-probability prediction, enables reliable long-horizon instruction following.

\subsection{Onboard Efficiency Analysis}
\label{sec:efficiency}
Table~\ref{tab:onboard_efficiency} reports complete-policy latency and peak memory on Jetson Orin NX (16 GB), measured after warm-up with matched inputs and BF16 precision. Under PyTorch, distillation reduces latency from $2958$ to $1322\,\mathrm{ms}$ ($2.24\times$ speedup) and memory from $8.3$ to $6.2\,\mathrm{GB}$. TensorRT further reduces student latency to $755\,\mathrm{ms}$ and memory to $4.5\,\mathrm{GB}$. Overall, the deployed student achieves a $3.92\times$ speedup and a $45.8\%$ memory reduction relative to the PyTorch teacher, which reduces the onboard inference burden and supports continuous flight.

\begin{table}[!ht]
\centering
\caption{Onboard efficiency comparison on Jetson Orin NX (16 GB).}
\label{tab:onboard_efficiency}
\small
\setlength{\tabcolsep}{3pt}
\renewcommand{\arraystretch}{1.05}
\begin{tabular*}{\columnwidth}{@{\extracolsep{\fill}}llcc@{}}
\toprule
Model & Runtime & Latency$\downarrow$ & Memory$\downarrow$ \\
 & & (ms) & (GB) \\
\midrule
Teacher & PyTorch & 2958 & 8.3 \\
Student & PyTorch & 1322 & 6.2 \\
\textbf{Student} & \textbf{TensorRT} & 755 & 4.5 \\
\bottomrule
\end{tabular*}

\end{table}

\subsection{Real-World Flight Experiments}
\label{sec:real}
We deploy the distilled student directly on the Jetson Orin NX without collecting additional training data or fine-tuning in the real-world deployment environments. Fig.~\ref{fig:real_flight} shows flights following long-horizon language instructions in a meeting room and a household environment. During trajectory execution, asynchronous streaming overlaps policy inference with motion execution, allowing the UAV to continue flying without stopping to wait for inference results. During real-world flights, the UAV reaches a maximum 3D speed of $0.757\,\mathrm{m/s}$ and a maximum absolute yaw rate of $26.55^\circ/\mathrm{s}$. 

\section{CONCLUSION}
\label{sec:conclusion}
We presented AeroWAM, a world action model with memory-guided progress awareness for onboard aerial vision-language navigation. Visual execution memory and joint action--termination prediction support maneuver tracking and reliable instruction transitions. AeroWAM achieves state-of-the-art performance on IndoorUAV and continuous real-world flight with fully onboard inference through model compression and asynchronous execution. Future work will explore richer, higher-level language goals by integrating autonomous exploration with instruction following.

\bibliographystyle{plainnat}
\bibliography{references}

\begin{thebibliography}{18}
\providecommand{\natexlab}[1]{#1}
\providecommand{\url}[1]{\texttt{#1}}
\expandafter\ifx\csname urlstyle\endcsname\relax
  \providecommand{\doi}[1]{doi: #1}\else
  \providecommand{\doi}{doi: \begingroup \urlstyle{rm}\Url}\fi

\bibitem[Adang et~al.(2026)Adang, Low, Shorinwa, and Schwager]{adang2025singer}
Maximilian Adang, JunEn Low, Ola Shorinwa, and Mac Schwager.
\newblock {SINGER}: An onboard generalist vision-language navigation policy for
  drones.
\newblock In \emph{ICRA}, pages 6438--6445, 2026.
\newblock \doi{10.1109/ICRA57385.2026.11697135}.
\newblock URL \url{https://arxiv.org/abs/2509.18610}.

\bibitem[Azuma et~al.(2026)Azuma, Miyanishi, Sakamoto, Kurita, Zhu,
  Khrapchenkov, Kawanabe, Iwasawa, and Matsuo]{azuma2026navwam}
Daichi Azuma, Taiki Miyanishi, Koya Sakamoto, Shuhei Kurita, Yaonan Zhu, Petr
  Khrapchenkov, Motoaki Kawanabe, Yusuke Iwasawa, and Yutaka Matsuo.
\newblock {NavWAM}: A navigation world action model for goal-conditioned visual
  navigation.
\newblock \emph{arXiv preprint arXiv:2606.13494}, 2026.
\newblock URL \url{https://arxiv.org/abs/2606.13494}.

\bibitem[Deng and Xu(2026)]{deng2026dreamfly}
Yan Deng and Fei Xu.
\newblock {DreamFly}: Causal memory and receding-horizon diffusion planning for
  aerial vision-language navigation.
\newblock \emph{arXiv preprint arXiv:2608.12308}, 2026.
\newblock URL \url{https://arxiv.org/abs/2608.12308}.

\bibitem[Fan et~al.(2026)Fan, Zhang, Xu, Teng, Dai, Cheng, and
  Fan]{fan2026airanchor}
Shanwei Fan, Bin Zhang, Zhiwei Xu, Yingxuan Teng, Siqi Dai, Lin Cheng, and
  Guoliang Fan.
\newblock {AirAnchor}: Bridging local and global spatial information for
  zero-shot aerial vision-and-language navigation.
\newblock \emph{arXiv preprint arXiv:2609.08442}, 2026.
\newblock URL \url{https://arxiv.org/abs/2609.08442}.

\bibitem[Gao et~al.(2026)Gao, Li, You, Liu, Li, Chen, et~al.]{gao2026openfly}
Yunpeng Gao, Chenhui Li, Zhongrui You, Junli Liu, Zhen Li, Pengan Chen, et~al.
\newblock {OpenFly}: A comprehensive platform for aerial vision-language
  navigation.
\newblock In \emph{ICLR}, 2026.
\newblock URL \url{https://openreview.net/forum?id=OKm3w71ymP}.

\bibitem[Karras et~al.(2022)Karras, Aittala, Aila, and
  Laine]{karras2022elucidating}
Tero Karras, Miika Aittala, Timo Aila, and Samuli Laine.
\newblock Elucidating the design space of diffusion-based generative models.
\newblock In \emph{NeurIPS}, 2022.

\bibitem[Kim et~al.(2026)Kim, Gao, Lin, Lin, Ge, Lam, Liang, Song, Liu, Finn,
  and Gu]{kim2026cosmos}
Moo~Jin Kim, Yihuai Gao, Tsung-Yi Lin, Yen-Chen Lin, Yunhao Ge, Grace Lam,
  Percy Liang, Shuran Song, Ming-Yu Liu, Chelsea Finn, and Jinwei Gu.
\newblock {Cosmos Policy}: Fine-tuning video models for visuomotor control and
  planning.
\newblock In \emph{ICLR}, 2026.
\newblock URL \url{https://arxiv.org/abs/2601.16163}.

\bibitem[Li et~al.(2025)Li, Huai, Li, Gao, Li, and Zheng]{li2025skyvln}
Tianshun Li, Tianyi Huai, Zhen Li, Yichun Gao, Haoang Li, and Xinhu Zheng.
\newblock {SkyVLN}: Vision-and-language navigation and {NMPC} control for
  {UAVs} in urban environments.
\newblock In \emph{IROS}, 2025.
\newblock URL \url{https://arxiv.org/abs/2507.06564}.

\bibitem[Liu et~al.(2026)Liu, Liu, Qiu, Qirong, and Lian]{liu2026indooruav}
Xu~Liu, Yu~Liu, Hanshuo Qiu, Yang Qirong, and Zhouhui Lian.
\newblock {IndoorUAV}: Benchmarking vision-language {UAV} navigation in
  continuous indoor environments.
\newblock \emph{Proc. AAAI Conf. Artif. Intell.}, 40\penalty0 (28):\penalty0
  23864--23872, 2026.
\newblock \doi{10.1609/aaai.v40i28.39562}.
\newblock URL \url{https://ojs.aaai.org/index.php/AAAI/article/view/39562}.

\bibitem[{NVIDIA} et~al.(2025){NVIDIA}, Agarwal, Ali, Bala, Balaji, Barker,
  et~al.]{nvidia2025cosmos}
{NVIDIA}, Niket Agarwal, Arslan Ali, Maciej Bala, Yogesh Balaji, Erik Barker,
  et~al.
\newblock {Cosmos} world foundation model platform for physical {AI}.
\newblock \emph{arXiv preprint arXiv:2501.03575}, 2025.
\newblock URL \url{https://arxiv.org/abs/2501.03575}.

\bibitem[Oquab et~al.(2024)Oquab, Darcet, Moutakanni, Vo, Szafraniec, Khalidov,
  Fernandez, Haziza, Massa, El-Nouby, Assran, Ballas, Galuba, Howes, Huang, Li,
  Misra, Rabbat, Sharma, Synnaeve, Xu, J{\'e}gou, Mairal, Labatut, Joulin, and
  Bojanowski]{oquab2024dinov2}
Maxime Oquab, Timoth{\'e}e Darcet, Th{\'e}o Moutakanni, Huy~V. Vo, Marc
  Szafraniec, Vasil Khalidov, Pierre Fernandez, Daniel Haziza, Francisco Massa,
  Alaaeldin El-Nouby, Mahmoud Assran, Nicolas Ballas, Wojciech Galuba, Russell
  Howes, Po-Yao Huang, Shang-Wen Li, Ishan Misra, Michael Rabbat, Vasu Sharma,
  Gabriel Synnaeve, Hu~Xu, Herv{\'e} J{\'e}gou, Julien Mairal, Patrick Labatut,
  Armand Joulin, and Piotr Bojanowski.
\newblock {DINOv2}: Learning robust visual features without supervision.
\newblock \emph{TMLR}, 2024.
\newblock URL \url{https://openreview.net/forum?id=a68SUt6zFt}.

\bibitem[{Team Wan} et~al.(2025){Team Wan}, Wang, Ai, Wen, et~al.]{wan2025wan}
{Team Wan}, Ang Wang, Baole Ai, Bin Wen, et~al.
\newblock {Wan}: Open and advanced large-scale video generative models.
\newblock \emph{arXiv preprint arXiv:2503.20314}, 2025.
\newblock URL \url{https://arxiv.org/abs/2503.20314}.

\bibitem[Wang et~al.(2026)Wang, He, Shen, Yang, Liu, and Chen]{wang2026magic}
Liuyi Wang, Zongtao He, Mengjiao Shen, Jingwei Yang, Chengju Liu, and Qijun
  Chen.
\newblock {MAGIC}: Meta-ability guided interactive chain-of-distillation for
  effective-and-efficient vision-and-language navigation.
\newblock \emph{IEEE Trans. Pattern Anal. Mach. Intell.}, 48\penalty0
  (10):\penalty0 11477--11493, 2026.
\newblock \doi{10.1109/TPAMI.2026.3692132}.
\newblock URL \url{https://arxiv.org/abs/2406.17960}.

\bibitem[Wu et~al.(2025)Wu, Zhu, Li, Du, Fan, Li, Han, Zhou, and
  Gao]{wu2025vlaan}
Yuze Wu, Mo~Zhu, Xingxing Li, Yuheng Du, Yuxin Fan, Wenjun Li, Zhichao Han, Xin
  Zhou, and Fei Gao.
\newblock {VLA-AN}: An efficient and onboard vision-language-action framework
  for aerial navigation in complex environments.
\newblock \emph{arXiv preprint arXiv:2512.15258}, 2025.
\newblock URL \url{https://arxiv.org/abs/2512.15258}.

\bibitem[Zhang et~al.(2025)Zhang, Gao, Yu, Peng, Zhao, Zhang, Cui, Chen, and
  Li]{zhang2025citynavagent}
Weichen Zhang, Chen Gao, Shiquan Yu, Ruiying Peng, Baining Zhao, Qian Zhang,
  Jinqiang Cui, Xinlei Chen, and Yong Li.
\newblock {CityNavAgent}: Aerial vision-and-language navigation with
  hierarchical semantic planning and global memory.
\newblock In \emph{ACL (Volume 1: Long Papers)}, pages 31292--31309, 2025.
\newblock \doi{10.18653/v1/2025.acl-long.1511}.
\newblock URL \url{https://aclanthology.org/2025.acl-long.1511/}.

\bibitem[Zhao et~al.(2026)Zhao, Xu, Feng, Zhang, Wang, Wang, Ji, Wang, Fang,
  Zheng, Zhang, Shang, Wu, Gao, Chen, and Li]{zhao2026worldvln}
Baining Zhao, Jiacheng Xu, Weicheng Feng, Xin Zhang, Zhaolu Wang, Haoyang Wang,
  Shilong Ji, Ziyou Wang, Jianjie Fang, Zhiheng Zheng, Weichen Zhang, Yu~Shang,
  Wei Wu, Chen Gao, Xinlei Chen, and Yong Li.
\newblock {WorldVLN}: Autoregressive world action model for aerial
  vision-language navigation.
\newblock \emph{arXiv preprint arXiv:2605.15964}, 2026.
\newblock URL \url{https://arxiv.org/abs/2605.15964}.

\bibitem[Zheng et~al.(2026)Zheng, Ban, Zhang, Zheng, and Zhou]{zheng2026onfly}
Guiyong Zheng, Yueting Ban, Mingjie Zhang, Juepeng Zheng, and Boyu Zhou.
\newblock {OnFly}: Onboard zero-shot aerial vision-language navigation toward
  safety and efficiency, 2026.
\newblock URL \url{https://arxiv.org/abs/2603.10682}.

\bibitem[Zhu et~al.(2025)Zhu, Qiao, Zhang, He, Wu, and Liu]{zhu2025minivln}
Junyou Zhu, Yanyuan Qiao, Siqi Zhang, Xingjian He, Qi~Wu, and Jing Liu.
\newblock {MiniVLN}: Efficient vision-and-language navigation by progressive
  knowledge distillation.
\newblock In \emph{ICRA}, pages 97--103, 2025.
\newblock \doi{10.1109/ICRA55743.2025.11127306}.
\newblock URL \url{https://arxiv.org/abs/2409.18800}.

\end{thebibliography}

\end{document}